\documentclass[11pt]{article}
\usepackage[preprint]{acl}
\usepackage{times}
\usepackage{latexsym}
\usepackage[T1]{fontenc}
\usepackage[utf8]{inputenc}
\usepackage{microtype}
\usepackage{graphicx}
\usepackage{booktabs}
\usepackage{placeins}
\usepackage{array}
\usepackage{enumitem}
\usepackage{colortbl}
\definecolor{VPTask}{HTML}{3878A8}
\definecolor{VPGroup}{HTML}{F1F3F5}
\newcommand{\vendoricon}[1]{\makebox[1.3em][l]{\raisebox{-0.12em}{#1}}}
\usepackage{amsmath}
\newif\ifincludesupplement
\includesupplementfalse
\newcommand{\withappendix}[1]{\ifincludesupplement#1\fi}

\title{Code-Native Visual Intelligence}
\author{Zechuan Zhang \quad Anmin Liu \quad Xinyu Zheng \quad Zongxin Yang \quad Yi Yang \\
  Zhejiang University \\
  \href{https://river-zhang.github.io/code-native-visual-intelligence/}{Project Page}}
\begin{document}
\makeatletter
\g@addto@macro\@maketitle{\begin{minipage}{\textwidth}
  \captionsetup{type=figure}
  \centering
  \includegraphics[width=.95\linewidth,trim=0 38bp 0 60bp,clip]{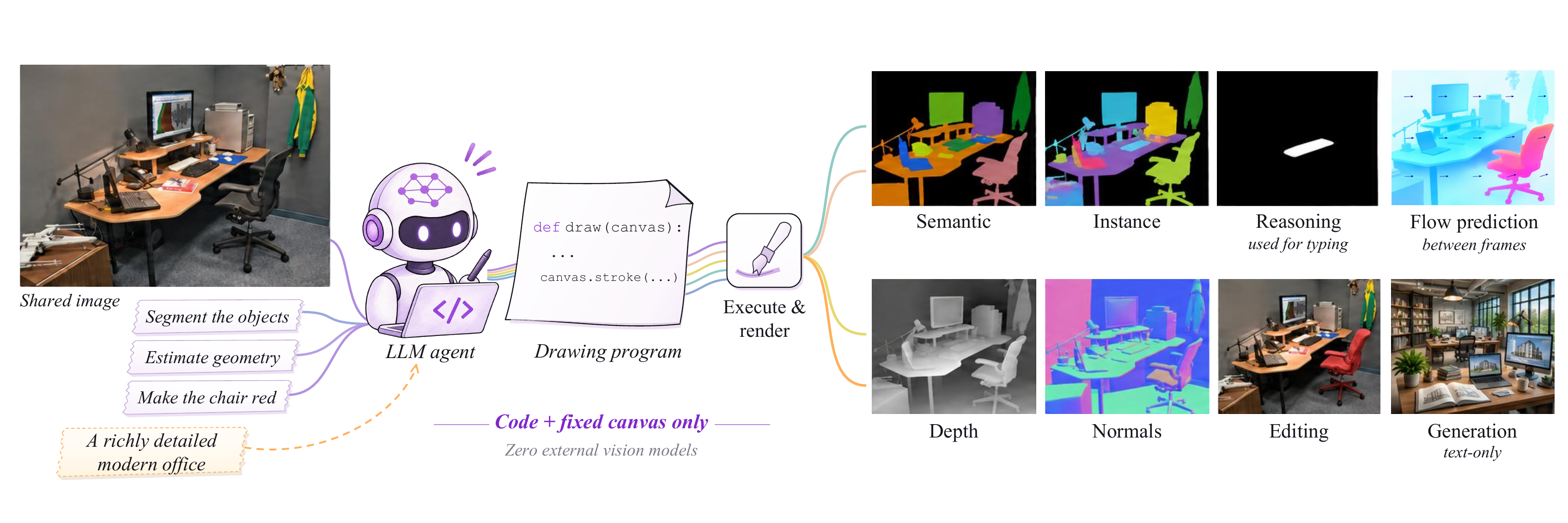}\par
  \caption{Code-Native Visual Intelligence (CVI) across nine vision tasks through a single executable canvas interface. Eight representative task outputs are shown. Generation uses a text prompt alone.}
  \label{fig:teaser}
  \vspace{6pt}
\end{minipage}
}
\makeatother
\maketitle

\linespread{0.95}\selectfont
\begin{abstract}
Visual outputs in AI typically come from trained neural decoders or scripts that call external vision tools. We introduce \textbf{Code-Native Visual Intelligence (CVI)}, a third paradigm in which a multimodal LLM solves vision tasks directly by writing standalone programs that compute over pixels and draw on a fixed canvas, without external vision models. Studying vision through executable code reveals that \emph{visual knowledge and visual capability are distinct}: \emph{perception}, \emph{reasoning}, and \emph{programming} operationalize \emph{semantic knowledge}, \emph{algorithmic knowledge}, and \emph{implicit visual priors}. Across twelve LLMs and 420 cases spanning nine tasks, performance tracks knowledge demands rather than output density. GPT-6 Astra surpasses referring and reasoning segmentation specialists (81.38\% cIoU, 75.70\% mIoU), and GPT-6.2 Sol matches frames for optical flow (1.928\,px EPE), while monocular geometry and photographic appearance lag. Reference programs given targets attain 97.41\% mask IoU, 0.0136 depth AbsRel, 0.094\,px flow EPE, and 40.29\,dB photographic PSNR. Yet models judge depth more accurately in text than in their own drawn maps (83.6\% versus 78.5\%): in three-model interventions, candidate outlines close Claude Fable~5.2's mask gap, sparse matches lower GPT-6.2 Sol's flow error to 1.233\,px (while a prescribed matcher hurts the GPT models yet rescues Fable), and regional slopes bring GPT-6.2 Astra into the specialist range (0.103 AbsRel). Finally, iterative coding agents gain 21.8--28.5 normalized points on visually verifiable editing, with limited gains in geometry and generation alignment at 24--75$\times$ the base token count.
\end{abstract}

\section{Introduction}

Executable programs increasingly let language models act beyond text: code can specify embodied control policies \citep{liang2023codepolicies}, query 3D scenes reconstructed from video \citep{wang2026wrap}, or generate symbolic graphics and interactive worlds \citep{zou2024vgbench,huang2026programmable,wu2026fastcwm}. In computer vision, however, multimodal LLMs are still evaluated mainly through question-answering benchmarks \citep{liu2024mmbench,yue2024mmmu}, while producing pixel-level outputs is left to dedicated neural decoders. We ask how far a multimodal LLM can go when its program must compute and draw the visual answer itself (Figure~\ref{fig:teaser}).

\suppressfloats[t]
\begin{figure}[t]
  \centering
  \includegraphics[width=\columnwidth]{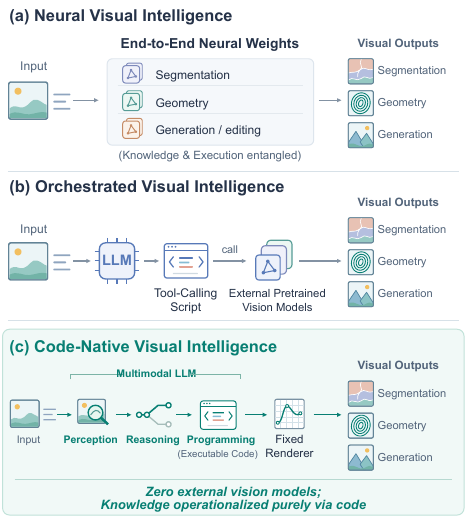}
  \caption{Three routes to visual outputs. In (a), a trained visual model produces the image. In (b), an LLM calls such a model through a script. In (c), the LLM writes the pixel-level procedure and a fixed renderer executes its drawing commands.}
  \label{fig:paradigms}
\end{figure}

Figure~\ref{fig:paradigms} distinguishes three routes to that answer. In \textbf{Neural Visual Intelligence}, a learned visual model maps the input directly to a mask, geometry field, or image, as in Painter, Marigold, and Open Vision Banana \citep{wang2023painter,ke2024marigold,jadon2026ovb}. In \textbf{Orchestrated Visual Intelligence}, an LLM writes a script that calls pretrained vision modules, as in VTOS and the workflows evaluated in ComfyBench \citep{ge2026vtos,xue2025comfybench}. In \textbf{Code-Native Visual Intelligence (CVI)}, the LLM specifies the pixel-level procedure itself. Its program can inspect source RGB arrays, match patches between frames, or infer how depth changes across a wall, drawing its answer with geometric primitives on a fixed renderer. The program, its strokes, and the rendered image all remain open to inspection.

\begin{figure*}[t]
  \centering
  \includegraphics[width=\textwidth]{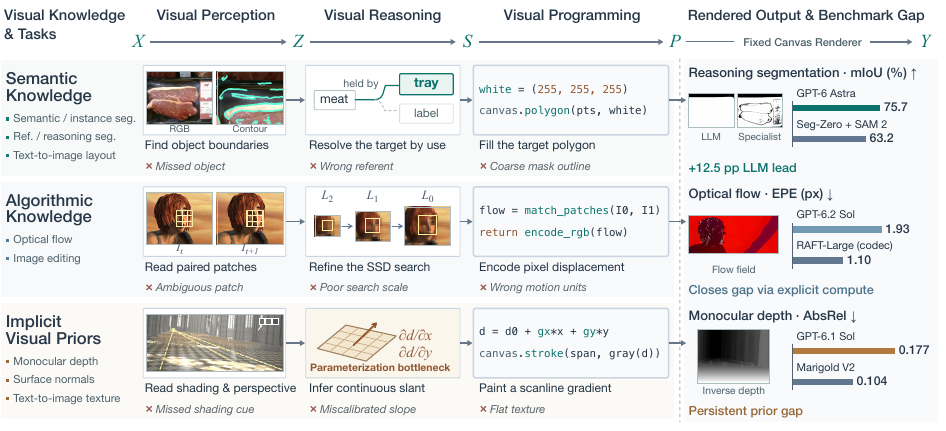}
  \caption{Visual knowledge and its expression in code. Rows follow a representative task from visual evidence ($Z$) through a strategy ($S$) and executable code ($P$) to a rendered output ($Y$). Contours, search windows, perspective guides, and the slant vector illustrate the operations. Code snippets use the benchmark canvas and flow codec. The right column pairs archived predictions with task-wide means. The segmentation panel compares the two masks for the same image. RAFT-Large uses the shared RGB codec (zero-motion EPE: 10.74 px). In the depth row, $d$ denotes relative inverse depth; the thumbnail is contrast-scaled for display.}
  \label{fig:framework}
\end{figure*}

\begingroup\clubpenalty=10000
\textbf{Visual knowledge and visual capability are distinct.} Answering which of two points lies nearer requires one isolated comparison; drawing a depth map requires encoding thousands of comparisons into a globally consistent field. By \emph{operationalizing visual knowledge through code}, CVI makes this distinction measurable: a model may recognize a target object yet draw an imprecise boundary, or judge relative depth correctly in text while reversing the same order on its canvas. Figure~\ref{fig:framework} relates three classes of task knowledge to the capabilities that turn visual evidence into an output, organizing our study around three questions:\par\endgroup

\textbf{RQ1. Visual knowledge.} What evidence of semantic knowledge, algorithmic knowledge, and implicit visual priors do frontier LLMs exhibit across visual tasks?

\textbf{RQ2. Operationalization.} How accurately can they express each kind of knowledge in a single program, and what improves when they can inspect and revise its output?

\textbf{RQ3. Bottlenecks.} When a drawing is wrong, which errors localize to perceptual evidence, inferred strategies or parameters, or code implementation?

We evaluate twelve LLMs on 420 cases spanning nine tasks in CVI-Bench (Figure~\ref{fig:benchmark_overview}), yielding four main findings that connect these questions:

\emph{Knowledge class over output density.} Performance follows the knowledge a task demands rather than whether its output is discrete or dense (Tab.~\ref{tab:main_results}). GPT-6 Astra exceeds referring and reasoning segmentation specialists at 81.38\% cIoU and 75.70\% mIoU, and GPT-6.2 Sol reaches 1.928\,px optical-flow endpoint error via explicit cross-frame matching (versus 1.095\,px for codec-matched RAFT-Large). Conversely, on implicit-prior tasks---monocular depth, surface normals, and photorealistic synthesis---the best LLMs (0.177 AbsRel, $25.52^\circ$ MAE) trail specialists (0.104, $13.50^\circ$) by a wide margin.

\emph{Canvas expressivity is not the limit.} Deterministic reference programs render accurate masks, geometry, motion, and natural photographs under the identical 100,000-stroke budget (Sec.~\ref{sec:renderer_ceiling}), isolating errors to the model rather than the renderer.

\emph{Surface parameterization bottlenecks implicit priors.} Across twelve models, direct depth QA outperforms readings from the archived benchmark maps (83.6\% vs.\ 78.5\%). In paired tests of Claude Fable~5.2, GPT-6.2 Sol, and GPT-6.2 Astra, candidate outlines lift Fable's masks to Astra's level and sparse matches cut GPT-6.2 Sol and Astra flow errors to 1.233 and 1.458\,px (while Fable improves only when an explicit matcher is prescribed), whereas depth requires regional depths and slopes to bring GPT-6.2 Astra into the specialist range at 0.103 AbsRel (Section~\ref{sec:paired_interventions}). Editing a single surface gradient in saved code causally flips dozens of depth orderings at fixed stroke counts (Section~\ref{sec:diagnostic}).

\emph{Visual verifiability governs agentic gains.} Coding agents improve most on image editing, where intermediate renders expose seams or leftover objects against source pixels, while geometry improves modestly and generation alignment barely shifts despite 24--75$\times$ the token cost (Section~\ref{sec:native_harness}).

\section{Related Work}

\paragraph{Neural visual models.}
Specialist models learn different mappings from pixels to targets: CorrCLIP predicts open-vocabulary semantic masks~\citep{corrclip}, Mask2Former separates instances~\citep{cheng2022mask2former}, LAVT grounds referring expressions~\citep{yang2022lavt}, and Seg-Zero reasons about a target before SAM~2 segments it~\citep{segzero,ravi2024sam2}. Marigold and FE2E estimate geometry from a single view~\citep{ke2024marigold,marigoldv2,fe2e}, while RAFT estimates motion between frames~\citep{teed2020raft}. Generalists share representations across tasks through image-space supervision in Painter and SegGPT~\citep{wang2023painter,wang2023seggpt}, sequence modeling in Unified-IO~2~\citep{lu2024unifiedio2}, or joint pretraining for understanding and generation~\citep{deng2025bagel}. Generative models support instruction-based editing~\citep{zhang2025context,zhang2026ifedit} and dense perception in Vision Banana and Open Vision Banana~\citep{visionbanana2026,jadon2026ovb}. These systems supply task-matched comparisons for outputs drawn by CVI programs.

\paragraph{Multimodal grounding and orchestrated tool use.}
MMBench, MMMU, and MathVista evaluate judgments expressed as answers to visual questions~\citep{liu2024mmbench,yue2024mmmu,lu2024mathvista}. MMVP shows that fine perceptual distinctions can already be difficult in this setting~\citep{tong2024mmvp}. Other models ground concepts at image coordinates~\citep{bai2025qwen25vl,deitke2024molmo}, manipulate images during reasoning~\citep{openai2025o3o4}, run pixel-level algorithms~\citep{yang2026codewithimage}, or draw intermediate sketches~\citep{hu2024visualsketchpad}. In VISPROG and ViperGPT, generated programs call external modules for visual operations~\citep{gupta2023visprog,suris2023vipergpt}. Our base harness gives the program raw pixels and a numerical runtime. This lets us compare a model's direct judgment with the spatial relation encoded in its final drawing.

\paragraph{Programmatic graphics and code world models.}
Code world models express interactive state transitions as programs~\citep{huang2026programmable,wu2026fastcwm}. Related systems represent customizable scenes~\citep{luo2026mundo} or query reconstructed 3D layouts~\citep{wang2026wrap}. In two dimensions, visual-to-code benchmarks cover compositional SVG~\citep{park2026compositionalsvg}, scientific plots~\citep{wu2025plot2code}, and webpages~\citep{si2025design2code}. Others test symbolic graphics~\citep{zou2024vgbench}, visual concepts drawn in code~\citep{sharma2024visioncheck}, pixel art~\citep{hong2026pixelbench}, and interactive sketching~\citep{hettige2026painterbench}. Coding agents can also render answer videos for symbolic reasoning tasks~\citep{luo2026solvevision} and revise chart code from visual feedback~\citep{rahman2026visedit}. We extend this line of work to outputs whose local errors have task-specific units, including mask overlap, surface-normal angle, and optical-flow endpoint error. Saved programs let us test which computations produced those errors.

\section{The Code-Native Visual Intelligence Framework}
\label{sec:framework}

\subsection{System and functional decomposition}
A CVI system is a tuple $(\mathcal M,\mathcal E,\mathcal R)$ comprising a multimodal LLM $\mathcal M$, a sandboxed numerical execution environment $\mathcal E$, and a fixed renderer $\mathcal R$. The input $X$ contains the task instruction and any source images. The model writes a Python program $P$. In our implementation, $P$ has access to the source RGB arrays, NumPy, and a canvas API with \texttt{stroke}, \texttt{polygon}, \texttt{ellipse}, and \texttt{clip}. The sandbox excludes network access and pretrained vision modules. Execution produces a sequence of drawing commands. The output is $Y=\mathcal R(\mathcal E(P,X))$, with the renderer applying the commands to the task's initial canvas, which contains the source image for editing and is blank for the other tasks.

We describe the computation in Figure~\ref{fig:paradigms}c by the roles of its intermediate quantities:
{\small
\begin{equation}
X \xrightarrow{\text{Perception}} Z \xrightarrow{\text{Reasoning}} S
  \xrightarrow{\text{Programming}} P \xrightarrow{\mathcal E,\,\mathcal R} Y .
\label{eq:cvi_chain}
\end{equation}}
\textbf{Visual perception} extracts evidence $Z$, such as a boundary or a pair of image patches. \textbf{Visual reasoning} uses this evidence to infer a property or select a strategy $S$, such as the identity of a target, a correspondence search scale, or a surface slope. \textbf{Visual programming} expresses that choice as executable code $P$, whose strokes determine the rendered answer $Y$. A model can develop evidence and strategy together while writing code. We observe $P$ and $Y$ directly. Supplied cues, direct questions, and edits to $P$ allow us to test specific explanations for errors. In the agentic setting, the model can inspect intermediate renders $Y$ and revise $P$ before its final submission.

\subsection{The knowledge--capability matrix}
\label{sec:knowledge_matrix}
\begin{figure*}[t]
  \centering
  \includegraphics[width=\textwidth]{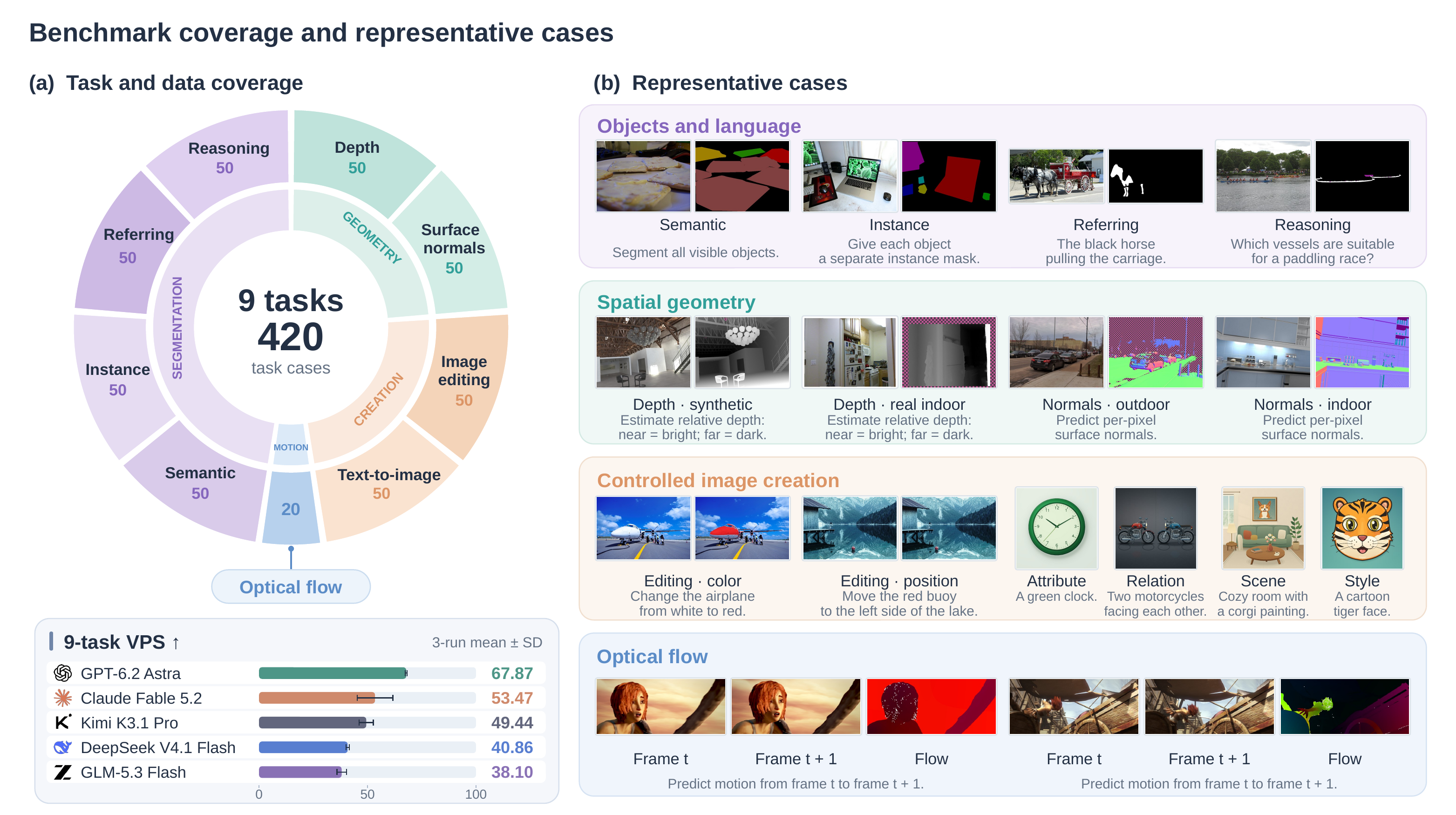}
  \caption{Benchmark tasks and examples. (a) Eight static-image tasks with 50 cases each and optical flow with 20 frame pairs: nine tasks and 420 cases in total. VPS bars use the scoring cohort in Table~\ref{tab:main_results} and show the highest-scoring model from each developer, with three-run means and standard-deviation whiskers. (b) Inputs and annotations for segmentation and geometry, LLM outputs for editing and generation, and paired frames with ground-truth flow.}
  \label{fig:benchmark_overview}
\end{figure*}

The rows of Figure~\ref{fig:framework} identify what knowledge a task draws on. The columns show how that knowledge enters the computation.

\textbf{Semantic knowledge} links objects, parts, functions, and relations~\citep{wang2025visualknowledge}. In the reasoning segmentation example, the question asks for a container used to sell meat. The model must locate plausible boundaries, identify the tray from its function, and fill its outline. Choosing the meat gives the wrong referent. Choosing the tray and cutting off its rim gives a different, spatial error. These demands also arise in semantic, instance, and referring segmentation, and in arranging objects into coherent layouts for text-to-image generation.

\textbf{Algorithmic knowledge} supplies procedures for computing quantities from observed pixels. In optical flow, a program can read two frames, search for matches across scales, and encode the displacement at each location. Repeated textures can make a patch ambiguous, a narrow search can miss large motion, and swapped vector components can spoil an otherwise correct match. Image editing likewise draws on explicit operations such as copying, warping, and blending source pixels.

\textbf{Implicit visual priors} relate appearance to properties that a single image leaves uncertain. Perspective and shading provide evidence of surface orientation. A depth program must infer how steeply a surface recedes and express that variation across its extent. A plausible boundary can enclose a wall whose predicted depth changes in the wrong direction. The same knowledge class contributes to surface normals and photographic texture. Tasks can involve all three classes: removing an object requires identifying it, modifying its footprint, and synthesizing the newly visible background.

\subsection{Expressivity of the fixed canvas renderer}
\label{sec:renderer_ceiling}
\begin{table*}[t]
\centering\small
\setlength{\tabcolsep}{2pt}
\renewcommand{\arraystretch}{1.05}
\begin{tabular*}{\textwidth}{@{\extracolsep{\fill}}lrrrrrrrrrrr@{}}
\toprule
& \multicolumn{4}{c}{\footnotesize\bfseries Semantic Knowledge} & \multicolumn{2}{c}{\footnotesize\bfseries Algorithmic Knowledge} & \multicolumn{3}{c}{\footnotesize\bfseries Implicit Visual Priors} & \multicolumn{2}{c}{\footnotesize\bfseries Overall} \\
\cmidrule(lr){2-5}\cmidrule(lr){6-7}\cmidrule(lr){8-10}\cmidrule(lr){11-12}
& \multicolumn{4}{c}{Segmentation (\%, $\uparrow$)} & Flow & Edit & Depth & Norm. & Gen.$^{\dagger}$ & & Avg. \\
Model & Sem. & Inst. & Ref. & Reas. & \makebox[41pt][r]{EPE$\downarrow$} & \makebox[41pt][r]{UGE$\uparrow$} & AbsRel$\downarrow$ & MAE$\downarrow$ & VQA$\uparrow$ & VPS$\uparrow$ & Rank$\downarrow$ \\
\midrule
\rowcolor{VPGroup}\multicolumn{12}{l}{\textbf{Frontier LLMs}} \\
\vendoricon{\includegraphics[width=1.05em,height=1.05em,keepaspectratio]{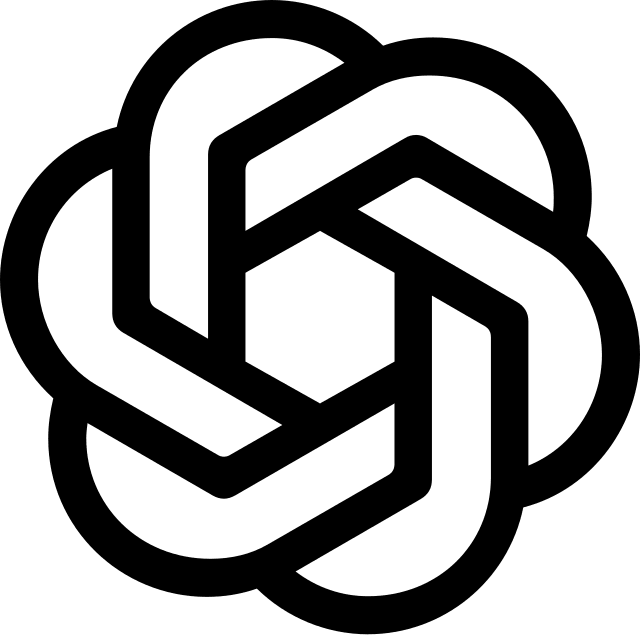}} GPT-6.2 Astra & \cellcolor{VPTask!7}54.56 & 68.29 & 77.82 & \cellcolor{VPTask!7}75.18 & \cellcolor{VPTask!7}2.509 & 3.00 & 0.178 & 25.65 & 0.883 & \cellcolor{VPTask!28}\textbf{67.87} & 3.56 \\
\vendoricon{\includegraphics[width=1.05em,height=1.05em,keepaspectratio]{figures/vendor_icons/openai.png}} GPT-6.1 Sol & 54.16 & \cellcolor{VPTask!7}70.72 & \cellcolor{VPTask!7}79.49 & \cellcolor{VPTask!16}\underline{75.60} & 4.107 & \cellcolor{VPTask!16}\underline{3.17} & 0.177 & 25.52 & 0.905 & \cellcolor{VPTask!16}\underline{67.70} & \cellcolor{VPTask!16}\underline{2.44} \\
\vendoricon{\includegraphics[width=1.05em,height=1.05em,keepaspectratio]{figures/vendor_icons/openai.png}} GPT-6 Astra & \cellcolor{VPTask!16}\underline{55.52} & 69.79 & \cellcolor{VPTask!28}\textbf{81.38} & \cellcolor{VPTask!28}\textbf{75.70} & 3.870 & \cellcolor{VPTask!7}3.07 & 0.194 & 25.84 & \cellcolor{VPTask!16}\underline{0.913} & \cellcolor{VPTask!7}67.25 & \cellcolor{VPTask!28}\textbf{2.22} \\
\vendoricon{\includegraphics[width=1.05em,height=1.05em,keepaspectratio]{figures/vendor_icons/openai.png}} GPT-6.1 Terra & \cellcolor{VPTask!28}\textbf{58.11} & \cellcolor{VPTask!16}\underline{75.27} & \cellcolor{VPTask!16}\underline{80.00} & 74.98 & 7.122 & 3.03 & 0.185 & 26.82 & \cellcolor{VPTask!7}0.909 & 63.93 & \cellcolor{VPTask!7}2.89 \\
\vendoricon{\includegraphics[width=1.05em,height=1.05em,keepaspectratio]{figures/vendor_icons/openai.png}} GPT-6.2 Sol & 54.39 & 60.29 & 72.06 & 69.93 & \cellcolor{VPTask!16}\underline{1.928} & 2.56 & 0.203 & 32.11 & 0.854 & 62.75 & 5.00 \\
\vendoricon{\includegraphics[width=1.05em,height=1.05em,keepaspectratio]{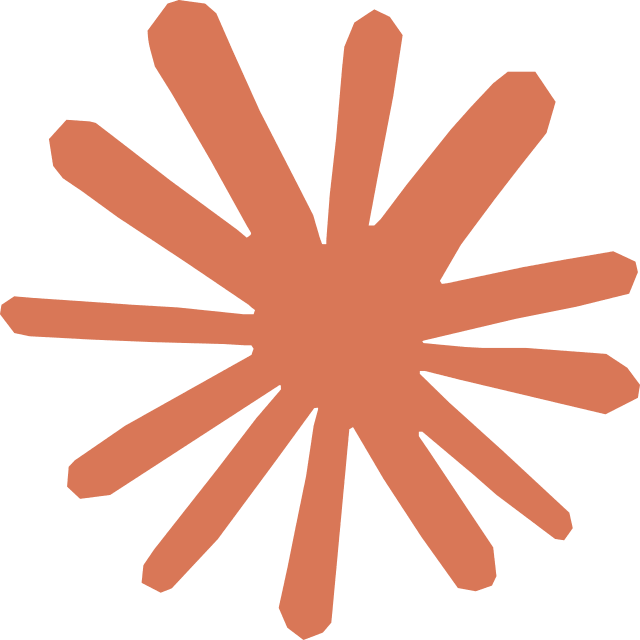}} Claude Fable 5.2 & 50.62 & 59.87 & 63.92 & 62.52 & 6.680 & 2.08 & 0.219 & 33.57 & 0.898 & 53.47 & 6.44 \\
\vendoricon{\includegraphics[width=1.05em,height=1.05em,keepaspectratio]{figures/vendor_icons/anthropic.png}} Claude Opus 5.5 & 49.18 & 59.93 & 68.66 & 62.61 & 8.014 & 2.06 & 0.210 & 33.64 & 0.888 & 52.59 & 6.89 \\
\vendoricon{\includegraphics[width=1.05em,height=1.05em,keepaspectratio]{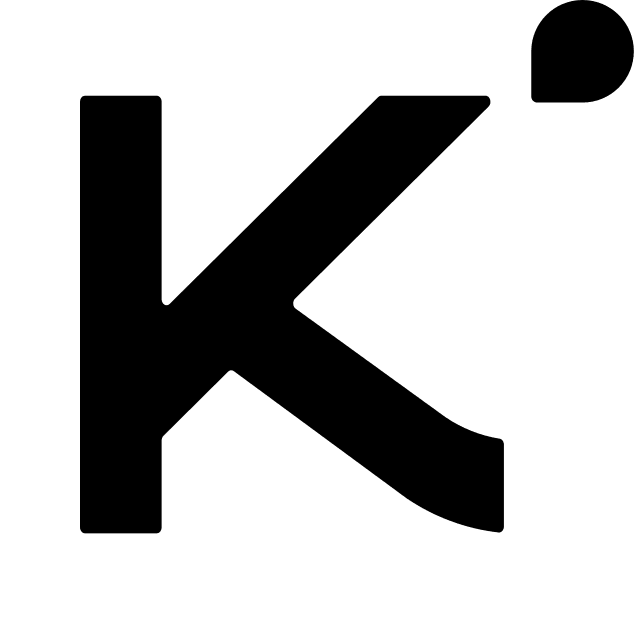}} Kimi K3.1 Pro & 51.23 & 58.52 & 61.36 & 60.17 & 23.537 & 2.10 & 0.223 & 35.57 & 0.895 & 49.44 & 8.22 \\
\vendoricon{\includegraphics[width=1.05em,height=1.05em,keepaspectratio]{figures/vendor_icons/anthropic.png}} Claude Sonnet 5.5 & 51.38 & 56.85 & 62.19 & 61.05 & 16.148 & 2.01 & 0.224 & 34.04 & 0.896 & 48.45 & 8.11 \\
\vendoricon{\includegraphics[width=1.05em,height=1.05em,keepaspectratio]{figures/vendor_icons/openai.png}} GPT-6 Luna & 44.98 & 55.87 & 59.96 & 61.77 & 13.130 & 1.98 & 0.244 & 38.68 & 0.846 & 45.42 & 9.78 \\
\vendoricon{\includegraphics[width=1.05em,height=1.05em,keepaspectratio]{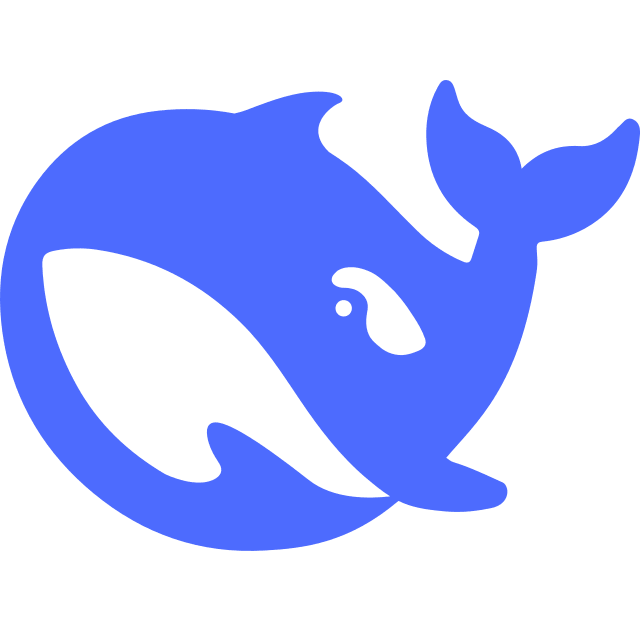}} DeepSeek V4.1 Flash & 34.69 & 33.43 & 54.03 & 50.81 & 14.676 & 1.71 & 0.245 & 38.19 & 0.866 & 40.86 & 10.44 \\
\vendoricon{\includegraphics[width=1.05em,height=1.05em,keepaspectratio]{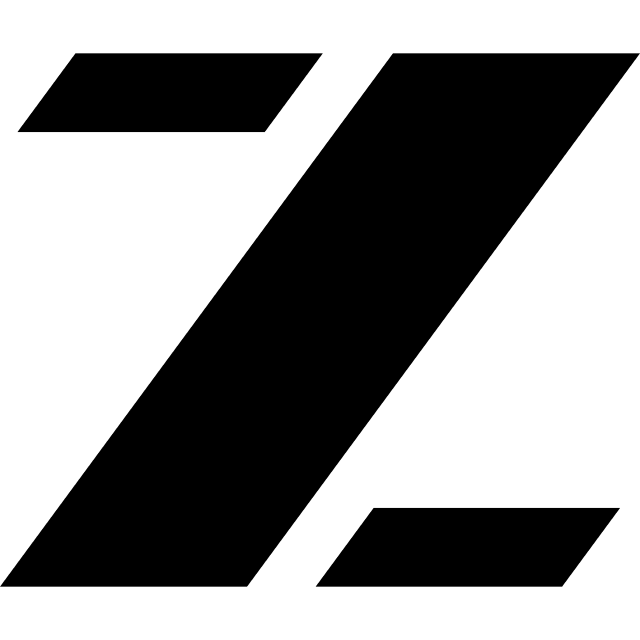}} GLM-5.3 Flash & 33.78 & 29.86 & 48.16 & 46.30 & 25.735 & 1.57 & 0.254 & 43.42 & 0.839 & 38.10 & 12.00 \\
\midrule
\rowcolor{VPGroup}\multicolumn{12}{l}{\textbf{Generalist visual models}} \\
\hspace{1.5em}OVB-4B & 21.43 & 17.74 & 48.15 & 44.01 & \textcolor{gray}{--} & 2.20 & \cellcolor{VPTask!7}0.107 & \cellcolor{VPTask!16}\underline{18.14} & 0.838 & \textcolor{gray}{--} & \textcolor{gray}{--} \\
\hspace{1.5em}OVB-9B & 27.99 & 15.52 & 48.02 & 47.81 & \textcolor{gray}{--} & 2.76 & \cellcolor{VPTask!28}\textbf{0.101} & \cellcolor{VPTask!7}19.64 & 0.862 & \textcolor{gray}{--} & \textcolor{gray}{--} \\
\midrule
\rowcolor{VPGroup}\multicolumn{12}{l}{\textbf{Specialist visual models}} \\
\hspace{1.5em}CorrCLIP & 40.73 & \textcolor{gray}{--} & \textcolor{gray}{--} & \textcolor{gray}{--} & \textcolor{gray}{--} & \textcolor{gray}{--} & \textcolor{gray}{--} & \textcolor{gray}{--} & \textcolor{gray}{--} & \textcolor{gray}{--} & \textcolor{gray}{--} \\
\hspace{1.5em}Mask2Former Swin-L & \textcolor{gray}{--} & \cellcolor{VPTask!28}\textbf{75.56} & \textcolor{gray}{--} & \textcolor{gray}{--} & \textcolor{gray}{--} & \textcolor{gray}{--} & \textcolor{gray}{--} & \textcolor{gray}{--} & \textcolor{gray}{--} & \textcolor{gray}{--} & \textcolor{gray}{--} \\
\hspace{1.5em}LAVT Swin-B & \textcolor{gray}{--} & \textcolor{gray}{--} & 51.51 & \textcolor{gray}{--} & \textcolor{gray}{--} & \textcolor{gray}{--} & \textcolor{gray}{--} & \textcolor{gray}{--} & \textcolor{gray}{--} & \textcolor{gray}{--} & \textcolor{gray}{--} \\
\hspace{1.5em}Seg-Zero-7B + SAM 2 & \textcolor{gray}{--} & \textcolor{gray}{--} & \textcolor{gray}{--} & 63.24 & \textcolor{gray}{--} & \textcolor{gray}{--} & \textcolor{gray}{--} & \textcolor{gray}{--} & \textcolor{gray}{--} & \textcolor{gray}{--} & \textcolor{gray}{--} \\
\hspace{1.5em}Marigold V2 & \textcolor{gray}{--} & \textcolor{gray}{--} & \textcolor{gray}{--} & \textcolor{gray}{--} & \textcolor{gray}{--} & \textcolor{gray}{--} & \cellcolor{VPTask!16}\underline{0.104} & \textcolor{gray}{--} & \textcolor{gray}{--} & \textcolor{gray}{--} & \textcolor{gray}{--} \\
\hspace{1.5em}FE2E & \textcolor{gray}{--} & \textcolor{gray}{--} & \textcolor{gray}{--} & \textcolor{gray}{--} & \textcolor{gray}{--} & \textcolor{gray}{--} & \textcolor{gray}{--} & \cellcolor{VPTask!28}\textbf{13.50} & \textcolor{gray}{--} & \textcolor{gray}{--} & \textcolor{gray}{--} \\
\hspace{1.5em}GPT Image 2.6 Flare & \textcolor{gray}{--} & \textcolor{gray}{--} & \textcolor{gray}{--} & \textcolor{gray}{--} & \textcolor{gray}{--} & \cellcolor{VPTask!28}\textbf{4.14} & \textcolor{gray}{--} & \textcolor{gray}{--} & \cellcolor{VPTask!28}\textbf{0.942} & \textcolor{gray}{--} & \textcolor{gray}{--} \\
\hspace{1.5em}RAFT-Large & \textcolor{gray}{--} & \textcolor{gray}{--} & \textcolor{gray}{--} & \textcolor{gray}{--} & \cellcolor{VPTask!28}\textbf{1.072}$^{\ddagger}$ & \textcolor{gray}{--} & \textcolor{gray}{--} & \textcolor{gray}{--} & \textcolor{gray}{--} & \textcolor{gray}{--} & \textcolor{gray}{--} \\
\bottomrule
\end{tabular*}
\caption{Nine-task results (three-run LLM means). Shading marks the top three, bold the best, and underline the runner-up. VPS averages normalized scores (Section~\ref{sec:overall}). Avg. Rank averages task ranks among twelve LLMs. MAE is in degrees, EPE in pixels, UGE on a 1--5 scale. Dashes mark unavailable scores. $^{\dagger}$Tasks draw on multiple knowledge classes (Section~\ref{sec:knowledge_matrix}). Editing pairs algorithmic pixel transport with background priors. Generation requires implicit priors for photographic appearance (VIEScore, Section~\ref{sec:implicit_priors}) and semantic layout alignment (VQAScore, reported here and used in VPS). $^{\ddagger}$1.095\,px after the shared RGB flow codec (1.10\,px rounded in Figure~\ref{fig:framework}).}
\label{tab:main_results}
\end{table*}

\begin{figure*}[t]
  \centering
  \includegraphics[width=\textwidth]{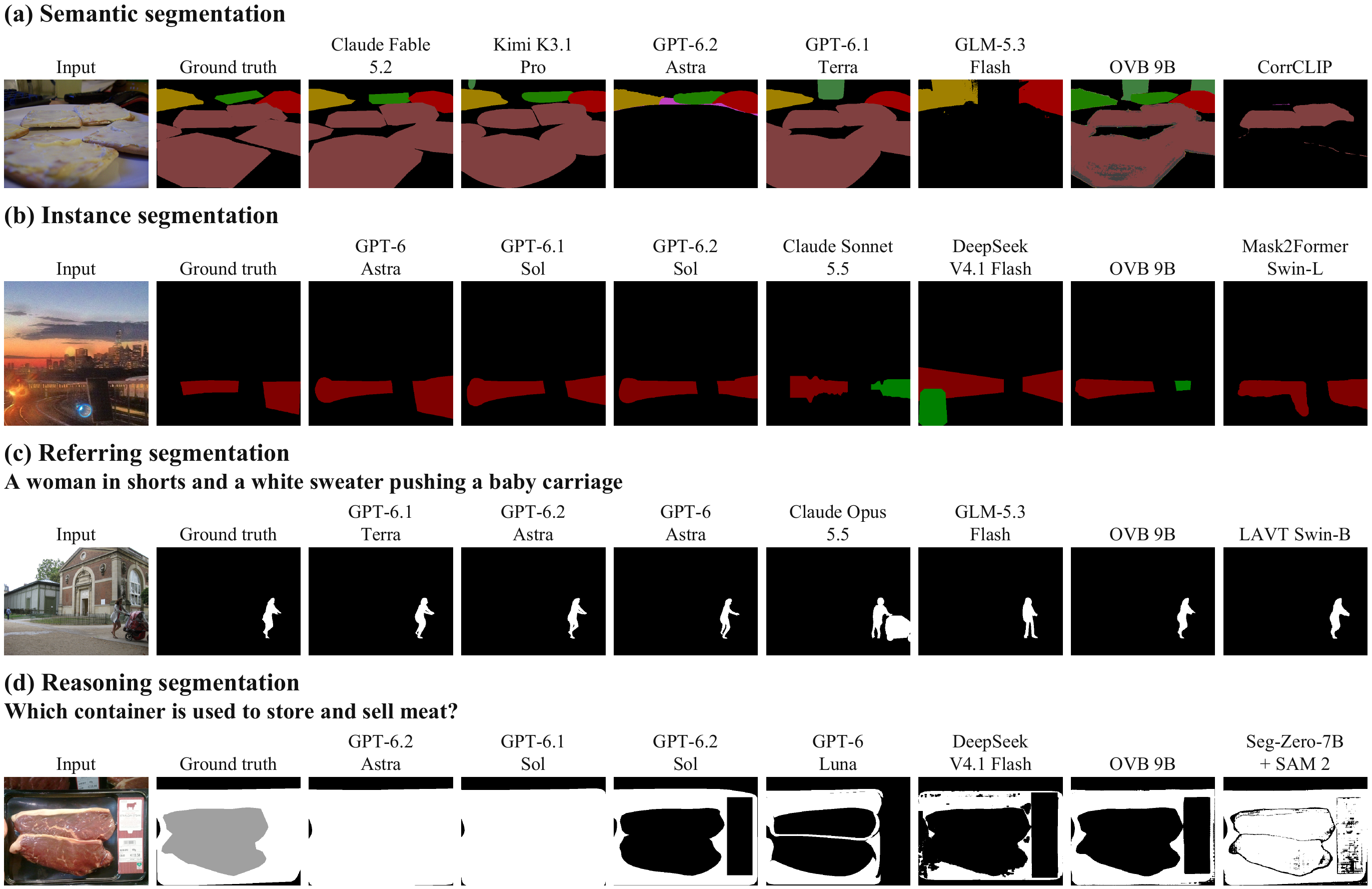}
  \caption{\textbf{Semantic Knowledge: Segmentation Outputs.} Five LLMs span each case's performance range, including a leader by three-run median score. Each panel shows the model's median run. OVB-9B and the specialist share the same input. Colors distinguish classes or instances. Binary masks identify the target. In (d), ground truth marks the container in white, background in black, and pixels excluded from scoring in gray.}
  \label{fig:segmentation_results}
\end{figure*}

\begin{figure*}[t]
  \centering
  \includegraphics[width=0.95\textwidth]{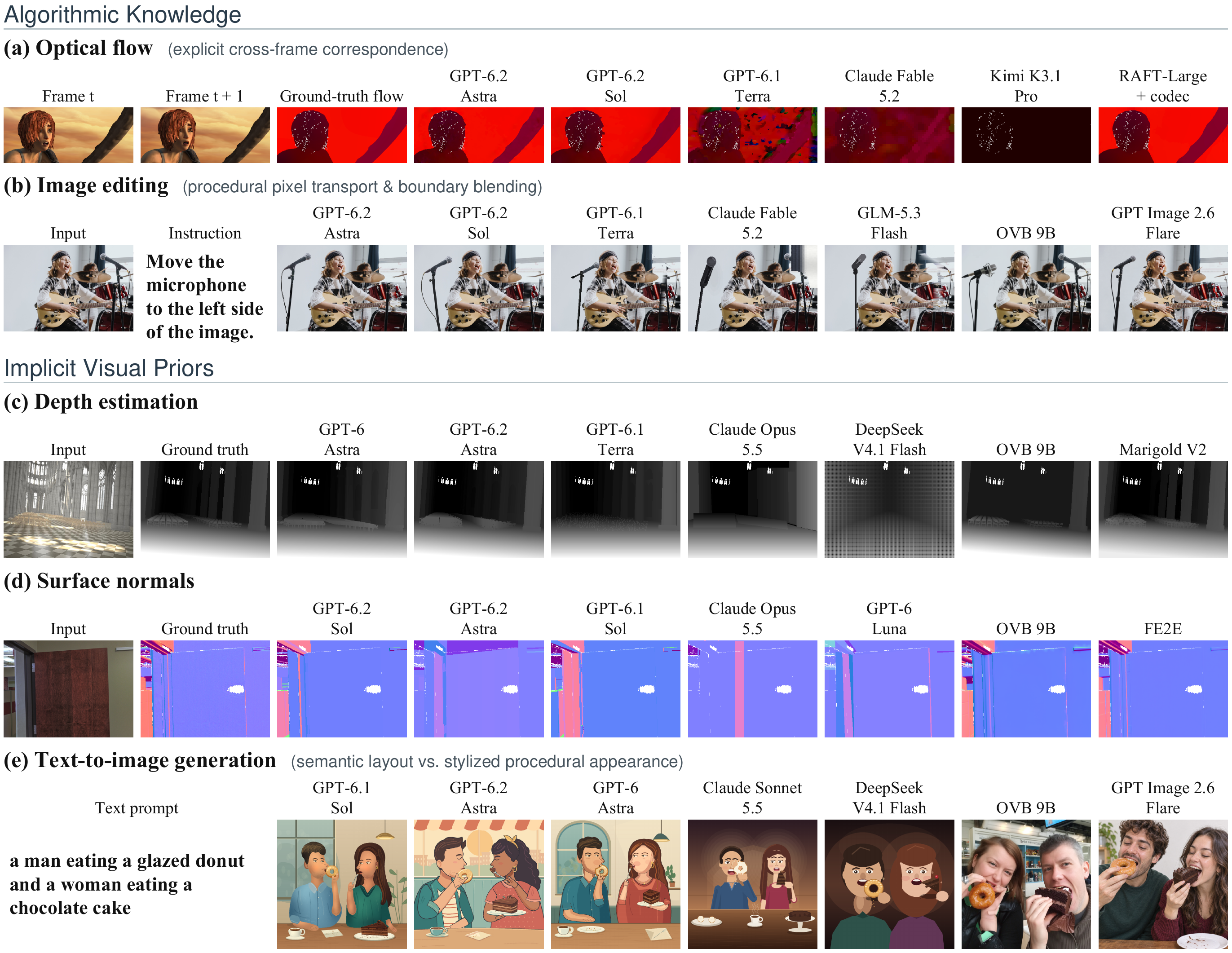}
  \caption{Algorithmic Knowledge (a--b) and Implicit Visual Priors (c--e). Model and run selection follow Figure~\ref{fig:segmentation_results}. Depth uses affine alignment and a shared grayscale range per case. Normals use a common camera convention. Flow fields share a color scale and show RAFT-Large after the shared codec.}
  \label{fig:geometry_creation_motion_results}
\end{figure*}

How much error persists when a program already knows the desired output? We construct deterministic reference programs $P^\star$ from target masks, depth maps, flow fields, or photographs. They use the benchmark canvas, task-specific encodings, and at most 100,000 recorded strokes per image (Section~\ref{sec:base}). The compilers paint horizontal runs of constant color. For photographs, they subdivide runs where a shorter segment reduces squared RGB error. This control measures attainable fidelity on known targets, including losses from resizing, quantization, and stroke limits.

On 20 cases per task, the reference programs attain 97.41\% mean IoU on reasoning masks, 0.0136 AbsRel on indoor depth, and 0.094\,px EPE on Sintel flow. On 20 known photographs at $512\times512$ pixels, they achieve a mean reconstruction PSNR of 40.29\,dB. Thus a fixed canvas can represent fine spatial structure and natural image detail at this budget. The photographic control measures fidelity to an available image; text-to-image generation additionally requires the model to infer the scene and its appearance from a prompt.

\section{Benchmark and Evaluation Protocol}
\label{sec:benchmark}

\subsection{Tasks Mapped to Visual Knowledge}
\label{sec:task_knowledge}
CVI-Bench contains 420 cases across nine tasks (Figure~\ref{fig:benchmark_overview}). Each static task has 50 cases in five groups of ten. Optical flow adds 20 frame pairs from ten Sintel sequences, each represented by a Clean and a Final rendering~\citep{butler2012sintel}.

We group semantic, instance, referring, and reasoning segmentation under \emph{Semantic Knowledge}, optical flow and image editing under \emph{Algorithmic Knowledge}, and depth, surface normals, and text-to-image generation under \emph{Implicit Visual Priors}. COCO supplies class and instance masks, RefCOCOg supplies referring expressions, and ReasonSeg supplies questions about an object's function or relation to its surroundings~\citep{coco,refcocog,lai2024lisa}. Flow uses cross-frame correspondences. Depth and normals each use 10 NYUv2, 20 DIODE, and 20 Hypersim images~\citep{nyuv2,diode,hypersim}.

Editing and generation also draw on secondary knowledge. GIE-Bench edits~\citep{gie} require target localization and priors for the background exposed by pixel transport. PartiPrompts generation~\citep{parti} requires semantic layout as well as photographic appearance. We score these separately. Source images retain their aspect ratio and have at most 512 pixels on the long side. Generation uses a blank $1024\times1024$ canvas.

\subsection{Base and Agentic Harnesses}\label{sec:base}
In the single-pass Base harness, each model receives the instruction, source images where applicable, and the canvas API in a fresh context. The generated Python program can read RGB arrays and use NumPy. External vision models, network access, and other renderers are disabled. The canvas records at most 100,000 strokes, including scanlines used to fill shapes. Editing starts from the source image. Class and instance masks use palettes, binary masks use two labels, depth is brighter for nearer points, and normals and flow encode vectors in RGB. Before scoring, we replay the recorded strokes and verify a pixel-exact match. We sample three independent programs per case. The base model sees neither annotations nor rendered feedback.

For the 400 static-image cases, Codex and Claude Code can keep a program across turns, inspect its intermediate renders, and revise it. We score the final rendered image for each agent and case. We compare it with the same model's three-run Base mean.\withappendix{ Appendix~\ref{sec:setup_details} gives the harness settings and token accounting.}

\subsection{Metrics, Aggregate Score, and Baselines}\label{sec:metrics}\label{sec:overall}
Table~\ref{tab:main_results} reports task-native metrics averaged over three rounds. For semantic masks we pool intersections and unions across images within each class, then average class IoUs. Referring segmentation uses cumulative foreground IoU, reasoning segmentation uses mean per-image IoU, and instance segmentation uses class-agnostic F1 at an IoU threshold of 0.5. Geometry and motion errors are averaged over valid pixels within each image and then across cases, with depth evaluated after affine alignment in inverse depth. For the Visual Production Score (VPS), each task contributes a normalized score in $[0,1]$: the four mask IoU/F1 measures, the fractions of depth and normal predictions within a factor of 1.25 and $11.25^\circ$ respectively, scaled editing quality $(\mathrm{UGE}-1)/4$, generation VQAScore, and flow error reduction $\max(0,1-E/E_0)$ relative to zero motion ($E_0=10.743$\,px). For normalized task score $q_{m,t,r}$ of model $m$, the aggregate over $n=9$ tasks and $R=3$ rounds is
\begin{equation}
\mathrm{VPS}_m=\frac{100}{nR}\sum_{r=1}^{R}\sum_{t=1}^{n}q_{m,t,r}.
\label{eq:vps}
\end{equation}
Because the normalization scale is fixed, VPS does not shift across different model rosters. Whereas a model's average rank reflects only how often it places ahead of other LLMs, VPS also captures the magnitude of task-score differences. We report VPS only for models with complete nine-task results.

\paragraph{Baselines and judges.}\label{sec:setup}
Twelve frontier LLMs solve the same cases through the canvas API, using high reasoning effort where supported. OVB-4B and OVB-9B~\citep{jadon2026ovb} and the specialists run once per case with their own preprocessing. We compare masks with CorrCLIP, Mask2Former, LAVT, and Seg-Zero-7B with SAM~2~\citep{corrclip,cheng2022mask2former,yang2022lavt,segzero,ravi2024sam2}, geometry with Marigold~V2 and FE2E~\citep{marigoldv2,fe2e}, and flow with RAFT-Large~\citep{teed2020raft}, scored both directly and through the shared RGB codec. GPT Image~2.6 Flare supplies the image creation baseline.

GPT-6.1 Terra scores edits with the UGE rubric~\citep{imgedit} given the source, instruction, and output. For generation it sees the output alone and scores perceptual quality with VIEScore~\citep{viescore}. Both rubrics hide model and harness identity. CLIP--FlanT5-XXL VQAScore measures prompt alignment~\citep{vqascore}. Only the alignment score enters generation's contribution to VPS; VIEScore is analyzed separately.

\section{Operationalizing Visual Knowledge through Code}
\label{sec:results}

\begin{figure*}[t]
\centering
\includegraphics[width=\textwidth]{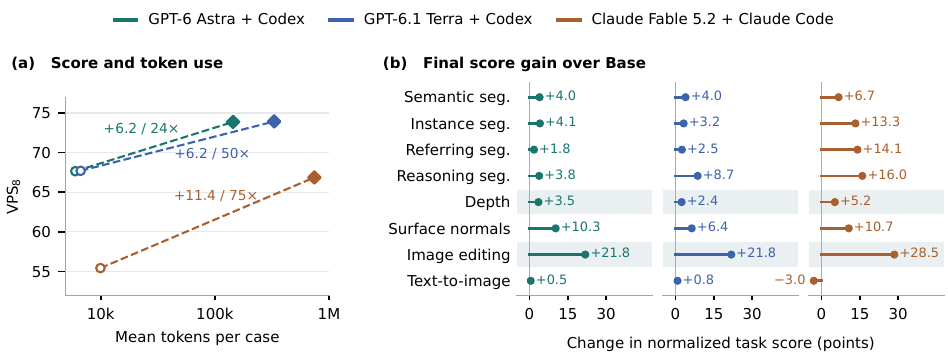}
\caption{Harness gains on 400 cases. (a) Open circles show the three-run Base mean and diamonds the final agent output. Labels give the score gain and token multiplier. (b) Each dot shows the final agent score minus the model's three-run Base mean for that task, in normalized points. Columns follow the legend order.}
\label{fig:harness_tradeoff}
\end{figure*}

\begin{figure}[!t]
  \centering
  \begingroup
  \sffamily\fontsize{7}{8}\selectfont
  \noindent\makebox[.323\linewidth]{Input}\hfill
  \makebox[.323\linewidth]{Base}\hfill\makebox[.323\linewidth]{Agentic final}\par
  \newcommand{\editingrow}[6]{%
    \noindent#3\hfill#4\hfill#5\par
    \vspace{1pt}{\bfseries #1 + #2}\par\noindent\parbox[t]{\linewidth}{\centering\strut #6\strut}\par}
  \input{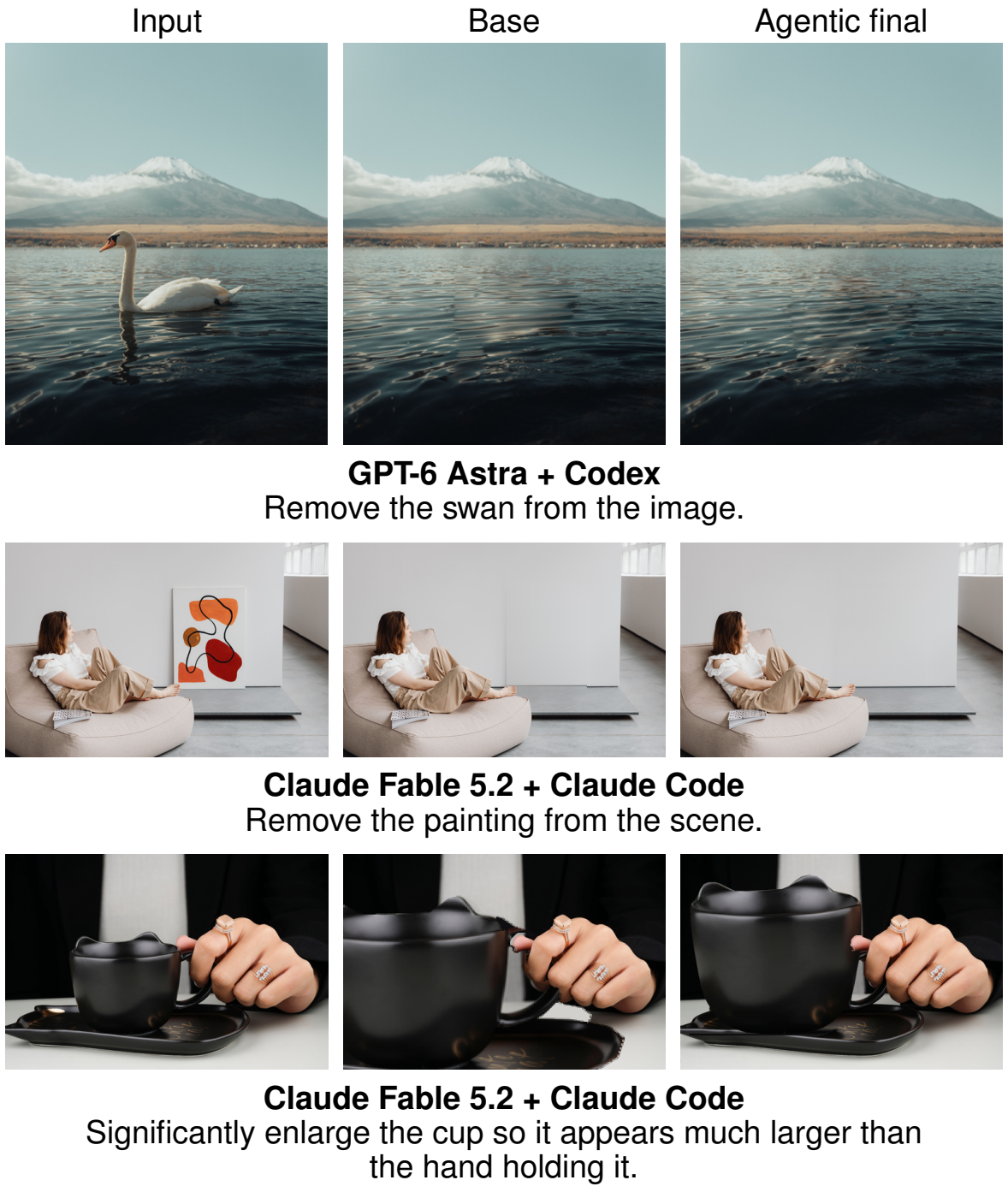}
  \vspace{4pt}
  \endgroup
  \caption{Image editing with Base and agentic harnesses. Base shows the median-scoring run of three; Codex and Claude Code show the final agent output.}
  \label{fig:harness_editing_examples}
\end{figure}

To address RQ1 and RQ2, we compare tasks with similar outputs and different sources of evidence. Table~\ref{tab:main_results} gives the nine-task results. GPT-6.2 Astra, GPT-6.1 Sol, and GPT-6 Astra score 67.87, 67.70, and 67.25 VPS. Giving the four task families (Figure~\ref{fig:benchmark_overview}a) equal weight preserves this ordering. The task-level comparisons show what these close aggregate scores conceal.

\subsection{Semantic Knowledge}
\label{sec:segmentation_results}
In Figure~\ref{fig:segmentation_results}c--d, GPT-6.2 Astra selects a woman from a relational description and a meat tray from a description of its use. Across the 50 cases per task, GPT-6 Astra reaches 81.38\% referring cIoU against 51.51\% for LAVT, and 75.70\% reasoning mIoU against 63.24\% for Seg-Zero with SAM~2. GPT-6.1 Terra reaches 58.11\% semantic mIoU against 40.73\% for CorrCLIP. Its instance F1 is 75.27\%, close to Mask2Former's 75.56\%. The leading LLM exceeds both OVB models on each task. In 10,000 paired case-bootstrap resamples, the 95\% intervals for the three IoU differences exclude zero. The instance F1 interval includes zero\withappendix{ (Appendix~\ref{sec:additional_validation})}.

Target selection and target extent can fail separately. Claude Opus~5.5 includes a baby carriage in the selected woman's mask, while GPT-6.2 Astra omits food regions in a crowded scene (Figure~\ref{fig:segmentation_results}a,c). Instance masks also require grouping disconnected parts and separating touching objects. An accurate referent ($Z\to S$) can therefore yield a poor mask if the boundary is missed in the image or encoded poorly in the polygon.

Semantic composition also matters when the input is text. GPT-6 Astra scores 0.913 on prompt alignment, above OVB-9B at 0.862 and below Flare at 0.942. Section~\ref{sec:implicit_priors} examines photographic appearance in the generation example (Figure~\ref{fig:geometry_creation_motion_results}e).

\subsection{Algorithmic Knowledge}
A second frame gives a program evidence for motion at each location. GPT-6.2 Sol partitions candidate motion regions, matches patches between frames, and refines displacements from coarse to fine (Fig.~\ref{fig:geometry_creation_motion_results}a). Its mean endpoint error of 1.928\,px is an 82.1\% reduction from the 10.743\,px zero-motion baseline. GPT-6.2 Astra reaches 2.509\,px. RAFT-Large reaches 1.072\,px directly and 1.095\,px after the same RGB codec. GPT-6.2 Sol ranks fifth by VPS and first among the twelve LLMs on flow. Here a short procedure computes a dense field from observable pixel differences.

A program can also reuse pixels in an edit. To move the microphone in Figure~\ref{fig:geometry_creation_motion_results}b, GPT-6.2 Astra copies source pixels to the destination. Its interpolation across the vacated region leaves a seam where the original image contains no example of the hidden background. On the editing set, GPT-6.1 Sol obtains 3.17 UGE, compared with 2.76 for OVB-9B and 4.14 for Flare. Moving visible content and reconstructing what it covered make different demands within the same instruction.

\subsection{Implicit Visual Priors}
\label{sec:implicit_priors}
In the cathedral scene, GPT-6.2 Astra identifies the columns and seats and draws a gradient along the receding floor. Errors persist around the seating and transitions between surfaces after affine depth alignment (Figure~\ref{fig:geometry_creation_motion_results}c). A single view gives perspective cues but leaves the rate of depth change uncertain. GPT-6.1 Sol obtains the lowest LLM depth error, 0.177 AbsRel, compared with 0.101 for OVB-9B and 0.104 for Marigold~V2. A similar error occurs in the normal map: a region-level vector captures the door's orientation and misses changes along its frame (Figure~\ref{fig:geometry_creation_motion_results}d). The best LLM angular error is $25.52^\circ$, versus $18.14^\circ$ for OVB-4B and $13.50^\circ$ for FE2E.

In the generation example, all five LLM outputs arrange the requested people and food using filled shapes, giving the scene an illustrated appearance. OVB-9B and Flare produce photographic textures. On the full generation set, GPT-6 Astra scores 7.50/10 on VIEScore perceptual quality~\citep{viescore}, compared with 7.10 for OVB-9B and 8.16 for Flare. The rubric penalizes visible artifacts, so clean vector shapes can score well with little photographic texture (Fig.~\ref{fig:geometry_creation_motion_results}e). The 40.29\,dB reconstruction control in Sec.~\ref{sec:renderer_ceiling} shows that the canvas can retain photographic detail when pixels are supplied. Generating that detail from a text prompt requires the program to specify photographic texture and appearance itself.

\subsection{Closed-Loop Agentic CVI}
\label{sec:native_harness}
A coding agent can inspect a render and revise the program that produced it ($Y_k\to Z_{k+1}\to S_{k+1}\to P_{k+1}$). Across the 400 static cases, the final render gains 6.22 eight-task static $\mathrm{VPS}_8$ points for GPT-6 Astra with Codex, 6.23 for GPT-6.1 Terra with Codex, and 11.44 for Claude Fable~5.2 with Claude Code (Fig.~\ref{fig:harness_tradeoff}a). Across these tasks, the respective total token counts reach 24.1, 49.7, and 75.0 times Base, including cached input\withappendix{ (usage accounting details in Appendix~\ref{app:native_harness})}.

Editing gains are largest for all three agents: 21.83, 21.83, and 28.50 normalized points, in the same order (Fig.~\ref{fig:harness_tradeoff}b). Fable gains 6.7--16.0 points across segmentation tasks, compared with 1.8--8.7 for the GPT models. Across agents, depth gains are 2.4--5.2 points and normals gain 6.4--10.7. By contrast, generation alignment changes by less than one point for either GPT model and falls by 2.99 points for Claude Fable~5.2.

The editing traces show why \emph{visual verifiability} can help (Fig.~\ref{fig:harness_editing_examples}). After a swan is removed, the surrounding waves show Codex both where the patch is visible and what texture to copy. Claude Code can likewise inspect whether the handle survived a cup resize. In these cases, a defect visible in $Y_k$ suggests a concrete edit to $P_k$. An RGB image gives the agent less direct feedback about the slope painted inside an apparently plausible depth region. Section~\ref{sec:diagnostic} tests the causal effect of editing such a surface slope directly in saved programs.

\section{Capability Bottleneck Analysis}
\label{sec:diagnostic}

For RQ3 we compare local judgments with the fields drawn by the same models, vary the evidence and parameters supplied to their programs, and replay individual programs with one term changed.

\subsection{Local Judgments and Programmed Depth}
\begin{figure*}[t]
\centering
\includegraphics[width=\textwidth]{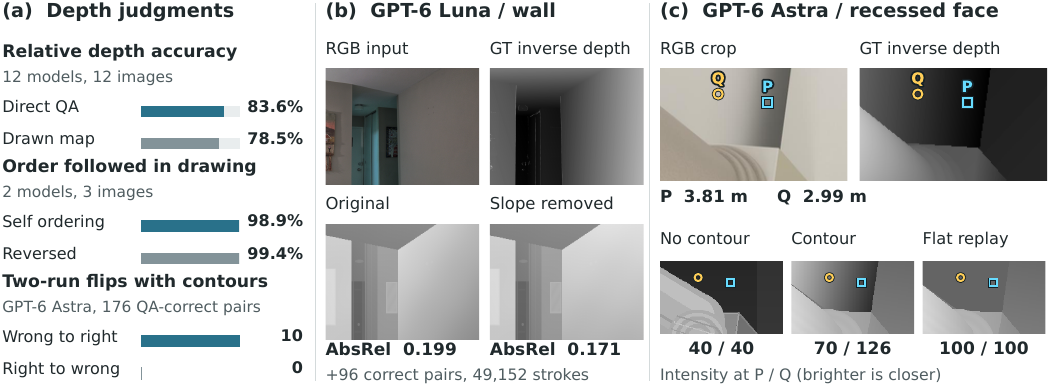}
\caption{Local depth judgments and surface gradients. (a) Direct QA and map accuracy, compliance with supplied orderings, and pairs corrected or lost in both runs with contours. (b) Removing the wall's horizontal slope corrects 96 additional pairs at the same stroke count. (c) On the recessed surface, contours restore the ordering of $P$ (square) and $Q$ (circle). Flattening the fitted gradient restores the tie. GT shows inverse depth scaled for display.}
\label{fig:diagnostic}
\end{figure*}

Across 12 scenes (142 scored point pairs) and all twelve models, direct pairwise questions (direct QA) recover relative depth more accurately than intensity readings from the archived benchmark maps (Figure~\ref{fig:diagnostic}a). Weighting scenes and models equally, accuracy is 83.6\% for direct QA and 78.5\% for map readings, a paired gap of 5.05 percentage points (95\% CI $[1.06,9.01]$). Direct QA alone is correct on 11.5\% of comparisons, compared with 6.5\% for maps alone. The questions identify the target coordinates, whereas the archived programs drew the whole scene before seeing those coordinates. The gap shows that models can answer local depth questions correctly even when their maps miss the same relations.

On three pilot scenes with GPT-6 Luna and GPT-6 Astra, providing six coordinates alone yields 72.8\% agreement with the models' prior direct QA. Supplying all 15 pairwise answers raises agreement to 98.9\%, and reversing every answer yields 99.4\% compliance with the reversed order. The programs can thus render the supplied relations in either direction. Replacing the models' answers with ground-truth orderings makes all 120 eligible anchor-pair readings correct, while accuracy on unprompted pairs rises only from 82.4\% to 83.0\%. Correcting sparse point judgments still leaves errors across the intervening scene.

To test whether surface extents help propagate anchor depths, we evaluate GPT-6 Luna and GPT-6 Astra on 20 held-out indoor scenes with 304 evaluation pairs withheld from the drawing prompts. Both conditions supply the RGB image and the true depth ordering of six anchors. The second image is either blank or shows anonymous contours of approximately planar regions, covering 59.2\% of the image on average and carrying no depth values. As Table~\ref{tab:surface_intervention} shows, GPT-6 Luna scores 78.3\% with either input. On the 12 complete Astra scenes, the estimated gain is 4.2 percentage points (scene-level 95\% CI $[-9.4,+15.4]$). Of 176 pairs GPT-6 Astra answered correctly without contours, 10 went from wrong in both drawings to right in both, with zero reversals. Mean whole-image AbsRel worsens for both models. Contours specify \emph{where} a depth function applies, yet leave its slope and offset relative to neighboring regions uncalibrated.

\begin{table}[t]
\centering\small
\setlength{\tabcolsep}{3pt}
\begin{tabular}{@{}lrrrr@{}}
\toprule
Aux.\ input & Map & $\Delta$ [95\% CI] & Direct QA & AbsRel \\
\midrule
\multicolumn{5}{@{}l}{\textit{GPT-6 Luna}}\\
Blank    & 78.3 & --- & 85.8 & 0.262 \\
Contours & 78.3 & $0.0\,[-6.0,+5.2]$ & 85.4 & 0.279 \\
\addlinespace[2pt]
\multicolumn{5}{@{}l}{\textit{GPT-6 Astra}}\\
Blank    & 77.3 & --- & 89.9 & 0.253 \\
Contours & 81.5 & $+4.2\,[-9.4,+15.4]$ & 85.8 & 0.264 \\
\bottomrule
\end{tabular}
\caption{Surface contours and held-out depth accuracy. Both conditions supply RGB and the true ordering of six anchors. Map and direct QA accuracy (\%) weight within- and across-region pairs equally per scene. $\Delta$ is the change in map accuracy in percentage points (paired scene bootstrap, stratified by dataset). In model order, 15/12 scenes have four valid maps and both pair types, 18/18 contribute to direct QA, and 16/13 contribute to whole-image AbsRel (lower is better). Two scenes contain only cross-region pairs, and 11 of 160 first-pass programs exceeded stroke limits or failed execution.}
\label{tab:surface_intervention}
\end{table}

\subsection{Paired Interventions Across Knowledge Classes}
\label{sec:paired_interventions}
The indoor depth baseline starts from RGB alone, without the six anchors supplied in Table~\ref{tab:surface_intervention}. We compare three conditions on 20 reasoning masks, 20 indoor depth scenes (15 Hypersim, 5 NYUv2), and 20 Sintel frame pairs (Table~\ref{tab:paired_interventions}). In the decomposition of Equation~\eqref{eq:cvi_chain} and Figure~\ref{fig:framework}, A supplies perceptual evidence $Z$, leaving reasoning and programming to the model. B retains $Z$ and adds reasoning outputs $S$ (the target identity, regional inverse depths and slopes, or a matching strategy) to probe their implementation in code ($S\to P$). Condition~0 uses the original inputs. Each model contributes one scored output per case and condition under the same interface. For these models, Table~\ref{tab:main_results} averages three runs on 50 cases per static task and 20 flow pairs. Programs can read the original RGB arrays and draw at most 100,000 strokes.

\begin{table*}[t]
\centering
\small
\newcommand{\pairci}[1]{{\footnotesize\color{black!78}$#1$}}
\renewcommand{\arraystretch}{1.09}
\setlength{\tabcolsep}{2.5pt}
\begin{tabular*}{\textwidth}{@{\extracolsep{\fill}}lrrr rr rr@{}}
\toprule
 & \multicolumn{3}{c}{\textbf{Condition mean}} & \multicolumn{2}{c}{\textbf{Supplying $Z$} ($A-0$)} & \multicolumn{2}{c}{\textbf{Adding $S$} ($B-A$)} \\
\cmidrule(lr){2-4}\cmidrule(lr){5-6}\cmidrule(l){7-8}
Model & Raw (0) & Evidence (A) & Guided (B) & Change & 95\% CI & Change & 95\% CI \\
\midrule
\multicolumn{4}{@{}l}{\textbf{Reasoning segmentation}\quad {\footnotesize mIoU (\%) $\uparrow$}} & \multicolumn{2}{c}{\footnotesize\itshape Candidate outlines} & \multicolumn{2}{c@{}}{\footnotesize\itshape Target ID and referent} \\[1pt]
GPT-6.2 Astra & 79.2 & 77.4 & 68.7 & $-1.8$ & \pairci{[-9.6, +5.6]} & $-8.7$ & \pairci{[-16.8, -2.0]} \\
GPT-6.2 Sol & 73.6 & 72.8 & 71.5 & $-0.8$ & \pairci{[-8.3, +6.3]} & $-1.3$ & \pairci{[-5.6, +3.7]} \\
Claude Fable 5.2 & 62.2 & 77.8 & 78.6 & \textbf{+15.7} & \pairci{[+5.0, +27.3]} & $+0.7$ & \pairci{[-2.7, +4.3]} \\
\addlinespace[3pt]\cmidrule{1-8}
\multicolumn{4}{@{}l}{\textbf{Monocular depth}\quad {\footnotesize AbsRel $\downarrow$}} & \multicolumn{2}{c}{\footnotesize\itshape Planar contours} & \multicolumn{2}{c@{}}{\footnotesize\itshape Center inverse depth and slopes} \\[1pt]
GPT-6.2 Astra & 0.234 & 0.185 & 0.103 & $-0.049$ & \pairci{[-0.114, +0.016]} & \textbf{$-$0.082} & \pairci{[-0.129, -0.037]} \\
GPT-6.2 Sol & 0.255 & 0.196 & 0.132 & \textbf{$-$0.059} & \pairci{[-0.110, -0.015]} & $-0.065$ & \pairci{[-0.131, +0.003]} \\
Claude Fable 5.2 & 0.252 & 0.178 & 0.121 & \textbf{$-$0.074} & \pairci{[-0.130, -0.030]} & $-0.056$ & \pairci{[-0.115, +0.009]} \\
\addlinespace[3pt]\cmidrule{1-8}
\multicolumn{4}{@{}l}{\textbf{Optical flow}\quad {\footnotesize EPE (px) $\downarrow$}} & \multicolumn{2}{c}{\footnotesize\itshape Sparse matches} & \multicolumn{2}{c@{}}{\footnotesize\itshape Four-level block matcher} \\[1pt]
GPT-6.2 Astra & 2.101 & 1.458 & 4.747 & $-0.644$ & \pairci{[-1.651, +0.026]} & $+3.290$ & \pairci{[+1.427, +5.337]} \\
GPT-6.2 Sol & 2.154 & 1.233 & 4.858 & \textbf{$-$0.920} & \pairci{[-2.037, -0.165]} & $+3.624$ & \pairci{[+1.718, +5.645]} \\
Claude Fable 5.2 & 8.324 & 13.577 & 4.768 & $+5.253$ & \pairci{[-3.787, +17.570]} & \textbf{$-$8.809} & \pairci{[-21.045, -1.237]} \\
\bottomrule
\end{tabular*}
\caption{Paired interventions on 20 cases per task. A adds perceptual evidence $Z$ to the original inputs (0), testing reasoning and programming. B adds a reasoning output $S$ to probe visual programming ($S\to P$). Bold marks gains whose paired 95\% intervals exclude zero. Changes in mIoU are in percentage points.}
\label{tab:paired_interventions}
\end{table*}

Each difference uses the same cases and model interface across conditions. We compute pointwise 95\% intervals with 10,000 paired bootstrap draws, stratifying masks by question group and depth scenes by dataset. For flow we average Clean and Final passes within each of ten motion sequences, then resample sequences.

\paragraph{Reasoning segmentation.}
A shows randomly numbered outlines of the target and distractors proposed offline by SAM~2~\citep{ravi2024sam2}. Fable's mIoU rises from 62.2\% to 77.8\%, a paired gain of 15.7 points, bringing it close to Astra's 77.4\%. B names the referent and its number on the same overlay. The additional cue changes Fable by $+0.7$ points and Sol by $-1.3$, with both intervals spanning zero. Astra loses 8.7 points. The model sees the overlay, while its program can read only the original RGB array. On a cheerleading group, Astra's IoU falls from 87.6\% to 8.8\%. In a separate condition pairing a named referent and numerical bounding box with local edge cues, scores reach 80.9\%, 80.8\%, and 80.8\% for Astra, Sol, and Fable. Candidate outlines close Fable's boundary-perception gap ($X\to Z$). Naming the target yields no further gain for the two GPT models ($Z\to S$). In Astra's largest loss, the program transcribes just one polygon from the overlay for a group it previously drew with several ($S\to P$).

\paragraph{Monocular depth.}
A supplies outlines of approximately planar regions covering 59.2\% of the image on average. B adds each region's center inverse depth and two slopes. Astra's whole-image AbsRel falls from 0.185 to 0.103 (paired change $-0.082$, 95\% CI $[-0.129,-0.037]$). For scale, Marigold~V2 using RGB alone scores 0.117 on these same scenes. Sol and Fable also improve on average, with intervals spanning zero. On the 18 scenes with both within- and cross-region test pairs, balanced ordering accuracy increases by 13.2 points for Astra ($[5.6,21.9]$), 13.9 for Sol ($[6.6,22.2]$), and 7.3 for Fable ($[3.5,11.5]$). A separate numerical control isolates the contribution of slopes. On held-out pixels inside the annotated regions, adding two slopes to a constant inverse depth lowers AbsRel from 0.0961 to 0.0014 (paired change $-0.0948$, $[-0.1252,-0.0671]$).

\paragraph{Optical flow.}
Condition~0 aligns closely with the three-run baselines in Table~\ref{tab:main_results} ($2.101$, $2.154$, and $8.324$\,px EPE). Supplying 20 ground-truth correspondences ($Z$) lowers GPT-6.2 Sol to $1.233$\,px (paired change $-0.920$, 95\% CI $[-2.037, -0.165]$) and GPT-6.2 Astra to $1.458$\,px ($-0.644$, $[-1.651, +0.026]$). Both outperform deterministic interpolation of the same points ($3.152$\,px), and Sol even surpasses the best local fusion procedure among 58 deterministic variants from 24 strategy families tested on these pairs ($1.297$\,px on canvas replay; $1.058$ Clean, $1.536$ Final), approaching codec-matched RAFT-Large ($1.095$\,px). By contrast, sparse points alone do not rescue Claude Fable~5.2 ($13.577$\,px), whose self-written matcher assigns zero cost to non-overlapping out-of-bounds patches on \texttt{temple\_3} Clean ($122.11$\,px; excluding non-overlapping candidates in a fixed-stroke replay drops that frame to $26.66$\,px). Condition~B prescribes a fixed four-level RGB block matcher ($S$) whose deterministic replay yields $4.902$\,px. Following this prescribed strategy degrades Astra and Sol to $4.747$ and $4.858$\,px while lowering Fable to $4.768$\,px ($-8.809$, $[-21.045, -1.237]$)---pulling all three models to the accuracy of the specified algorithm through faithful code implementation ($S \to P$).

\subsection{Causal Replays of Surface Gradients}
\label{sec:surface_replays}
Editing the saved programs while holding stroke positions, widths, order, and counts fixed isolates the effect of a surface gradient in two cases. In the DIODE scene (Figure~\ref{fig:diagnostic}b), GPT-6 Luna darkens a foreground wall from left to right. Removing only that slope term preserves all 49,152 strokes, adds 96 correct unprompted pairs (585 to 681 of 897), and lowers AbsRel from 0.199 to 0.171. On a recessed Hypersim surface, $Q$ is nearer than $P$ (2.99 versus 3.81\,m; Figure~\ref{fig:diagnostic}c). Without contours, GPT-6 Astra selects $Q$ in direct QA, yet its two drawings give the points identical gray values ($40/40$ and $119/119$, in $P/Q$ order). With contours, both programs draw a gradient that puts $Q$ closer ($70/126$ and $46/52$), even though direct QA now selects $P$. Flattening only that gradient restores the ties ($100/100$ and $49/49$). Sparse orderings and region boundaries thus leave open a decisive step: parameterizing the direction and steepness of depth variation across each surface.\withappendix{ Appendix~\ref{sec:depth_diagnostic_appendix} reports per-model depth scores and scene inclusion criteria.}

\section{Discussion and Conclusion}
\label{sec:discussion}

A program can trace the object described by a question or compute motion from a pair of frames. Drawing an accurate depth field places another demand on the model: it must choose how quickly depth varies along a surface and how that surface joins its neighbors. The depth probes make the distinction measurable. Supplying sparse orderings corrects the annotated points, while editing a single slope can change dozens of orderings elsewhere in the image.

\paragraph{Supervising continuous geometry.}
One direction for multimodal post-training is to supervise the parameters that connect a visual judgment to a field. For a near-planar region, a model could predict a reference inverse depth and two slopes, render the implied field, and receive feedback on the signed depth changes between held-out points. Cross-boundary comparisons could supervise offsets between adjacent surfaces. A model could receive an accurate outline and still incur a measurable loss for reversing the gradient inside it. Normal fields offer a related test of whether a program preserves orientation within a region.

\paragraph{Testing the rendered program.}
In editing, a source image helps an agent identify what to repair (Section~\ref{sec:native_harness}). For geometry, a program could instead sample its own output at points with trusted depth orderings, identify ties or reversals, and test whether a local change improves the specified relations. Holding out additional points would show whether a repair transfers beyond the anchors. The Hypersim replay illustrates the need for an independent check: the rendered gradient ordered two points correctly even when the model's direct judgment reversed them.

\paragraph{Limitations.}
Our evaluation limits inputs to 512 pixels on the long side and caps renders at 100,000 recorded strokes. The agentic harness comparison covers the 400 static-image cases. Extending that comparison to iterative optical flow across frames is a direction for future work. In addition, editing (UGE) and generation perceptual quality (VIEScore) rely on a single blinded VLM judge (GPT-6.1 Terra) that also belongs to one of the evaluated model families. The judge sees the source image, instruction, and output for editing and only the rendered output for generation. Both rubrics hide model and harness identities. Validating these subjective scores with cross-family judges remains useful future work.

\paragraph{Conclusion.}
CVI-Bench measures what visual knowledge twelve multimodal LLMs can express in executable programs. The evidence that helped depended on the task. Candidate outlines help Fable segment the target, point matches let Sol and Astra propagate motion accurately while a prescribed matcher rescues Fable, and supplied surface parameters bring Astra's depth error into the specialist range. Monocular geometry and photographic synthesis expose gaps in the continuous values and textures those programs assign. Retaining the program makes an individual prediction open to experiment: one can change the rule that painted a surface, replay the same strokes, and measure which spatial judgments change.

\FloatBarrier

\linespread{1}\selectfont
\setlength{\bibsep}{2pt plus .4pt minus .4pt}
\bibliography{references}

\end{document}